\documentclass[10pt,twocolumn]{article}
\usepackage[margin=0.75in]{geometry}
\usepackage[T1]{fontenc}
\usepackage{lmodern}
\usepackage{microtype}
\usepackage{booktabs}
\usepackage{array}
\usepackage{graphicx}
\usepackage{xcolor}
\usepackage{amsmath}
\usepackage{enumitem}
\usepackage{tikz}
\usepackage{capt-of}
\usepackage{placeins}
\usepackage{fontawesome5}
\usetikzlibrary{positioning,arrows.meta,fit,backgrounds,calc}
\usepackage[hidelinks]{hyperref}
\setlist{itemsep=2pt,topsep=4pt}
\newcommand{\REPOURL}{https://github.com/etienne1985/home-peace-rl}
\title{\vspace{-2cm}HomePeace: A Family-Conflict AI Helper\\Built on an 8B Model Trained with RL}
\author{Etienne Manderscheid\\Independent researcher\\\texttt{etienne.manderscheid@gmail.com}\\\url{https://homepeace.net} \and Tatiana Aroca\\Independent researcher\\\texttt{tatiaroca@gmail.com}}
\date{\vspace{-6mm}}

\begin{document}
\makeatletter
\twocolumn[{%
\@maketitle
\begin{center}\begin{minipage}{0.88\textwidth}\small
\centerline{\bfseries Abstract}\smallskip
We train an 8-billion-parameter open model to help people with everyday family friction: a cancelled dinner, a borrowed
car, homework that ends in tears, a sister who goes quiet. We chose 8B to
keep inference cheap: the deployed helper runs on one small CPU server. Training closed about two thirds
of the gap to its teacher, Claude Haiku~5.5: in blind comparisons on 324 held-out cases, its win share against the teacher rose from
0.12 to 0.37, where 0.50 is level. The helper's target behaviour is inspired by Nonviolent
Communication (NVC). For example, in one simulation a parent says they exploded because their son was late again;
underneath, they feel forgotten, because it was their birthday. The helper is trained to ask the right questions to
infer the person's underlying need and help them recognise it. It then offers a concrete solution, which a future version
could carry out in the style of an AI assistant. Missing a sign of danger carries a hard penalty in training.
Everything is trained and evaluated against simulated people: Claude Haiku~5.5 plays a person with a hidden need, a
conversational style and varying degrees of patience. We develop the helper's instructions with Haiku as the helper,
distil the resulting 2,600-word prompt into Qwen3-8B with supervised fine-tuning (SFT), and then run group relative
policy optimisation (GRPO) against the simulated people. Because an earlier GRPO run learnt to keep
conversations pleasant but shallow, the training judge also sees the person's hidden facts and ranks each group of the
model's conversations together with the teacher's, where there is one. We
also test a reward that adds a rubric written for each case. On the held-out cases, SFT brought most of the gain against the teacher (win share 0.32) and RL the rest (0.37,
95\% CI 0.34 to 0.41). With three training runs per reward, RL beat SFT on four measures: a blind judge comparing their conversations directly preferred RL's (win share
0.58, 0.55 to 0.62), the simulated person's outcome was better (0.65 against 0.55; +0.10, 0.05 to 0.14), more people
finished the conversation (80\% against 70\%), and the helper repeated itself less (18 against 32 chats with near-identical
messages). The 8B also repeated itself much less than a 4B, both untrained (near-identical messages in
17 against 71 of 102 chats) and after training with a similar reward (8 against 70 of 324), and it won their direct
comparison (0.63, 0.58 to 0.68). The rubric did not help: compared
directly, the model trained with it had a win share of 0.46 (0.43 to 0.49) against the one trained without it. Missed safety referrals were rare (3 of 150 for RL, 2 of 50
for SFT), and RL still drew out fewer hidden facts than SFT (37\% against 41\%), so part of the shortcut remains. We also describe
how feedback from the first real users reshaped the environment, and a deployment that pairs the 8B with Haiku as a
randomised comparison arm.
\end{minipage}\end{center}

\begin{center}\vspace{-1mm}
\begin{tikzpicture}[x=1cm,y=1cm, font=\scriptsize, >={Stealth[length=1.8mm]},
  every node/.style={execute at begin node={\hyphenpenalty=10000\exhyphenpenalty=10000}},
  box/.style={draw=black!40, rounded corners=2pt, fill=white, align=center, text width=46mm, inner sep=2.5pt},
  model/.style={box, draw=black!75, very thick, fill=blue!10, font=\scriptsize\bfseries},
  panel/.style={rounded corners=4pt, minimum width=51mm, minimum height=49mm, anchor=north},
  lab/.style={font=\footnotesize\bfseries, anchor=north}]
\node[panel, fill=green!7] at (2.6,0.25) {}; \node[lab] at (2.6,0.15) {1. SFT: imitate a teacher};
\node[panel, fill=blue!6] at (8.25,0.25) {}; \node[lab] at (8.25,0.15) {2. RL in simulation (GRPO)};
\node[panel, fill=orange!9] at (13.9,0.25) {}; \node[lab] at (13.9,0.15) {3. Live feedback, more RL};
\node[box] (teach) at (2.6,-1.0) {Haiku teacher with the\\2,600-word NVC prompt};
\node[box] (chats) at (2.6,-2.15) {Filtered teaching chats\\on synthetic family moments};
\node[model] (m1) at (2.6,-3.85) {Qwen3-8B + LoRA\\$\rightarrow$ helper after SFT};
\draw[->] (teach) -- (chats); \draw[->] (chats) -- node[right]{SFT} (m1);
\node[box] (person) at (8.25,-1.0) {Simulated person (Haiku):\\hidden need, style, patience};
\node[box] (judge) at (8.25,-2.3) {Judge (Haiku) ranks a group of chats;\\a safety rule is the hard limit};
\node[model] (m2) at (8.25,-3.85) {Helper after RL\\(deployed)};
\draw[->] (person) -- (judge);
\draw[->] (judge) -- node[right]{reward} (m2);
\node[box] (users) at (13.9,-0.95) {Real users chat with the deployed helper (A/B against Haiku)};
\node[box, align=left, text width=46mm] (sig) at (13.9,-2.4) {\textbf{1} {\color{green!50!black}\faThumbsUp}\,{\color{red!70!black}\faThumbsDown} on a reply $\rightarrow$ KTO\\
\textbf{2} comment on a reply $\rightarrow$ GRPO, DPO pairs\\\textbf{3} end-of-chat judge $\rightarrow$ GRPO\\\hspace*{2.2mm}(at most one per human item)};
\node[model] (m3) at (13.9,-3.85) {Helper after feedback RL};
\draw[->] (users) -- (sig); \draw[->] (sig) -- (m3);
\draw[->, very thick] (m1) -- (m2); \draw[->, very thick] (m2) -- node[above]{deploy} (m3);
\end{tikzpicture}\vspace{-1mm}

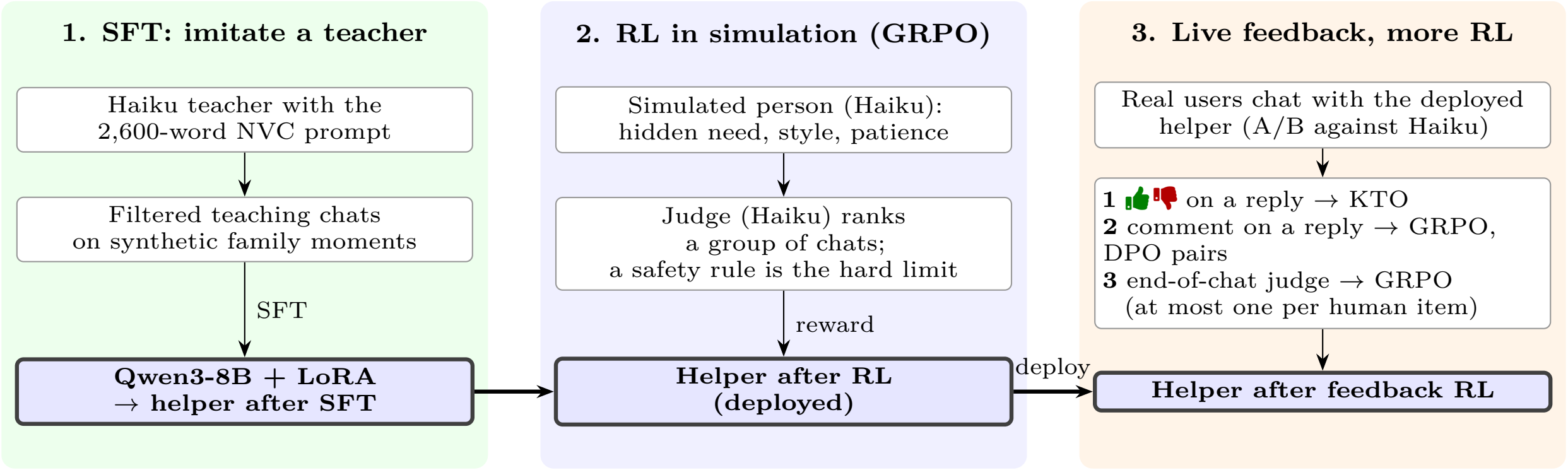
\captionof{figure}{HomePeace pipeline: SFT on teacher chats, GRPO against simulated people, then RL from real users' feedback.
Real users' feedback on an earlier version shaped the simulated person, the prompts and the judge.}
\label{fig:pipeline}\vspace{7mm}
\end{center}
}]
\makeatother

\section{Introduction}
Many family conflicts are small: a plan that keeps falling through, chores, a remark that stung. Repeated tension often
points to blind spots in understanding what we and the other person need, or how to ask for it. Triggered by a sensitive
topic, people slip into ``fight or flight'', and their ability to listen and explain shrinks just when they need it most.

The core idea of Nonviolent Communication (NVC) \cite{rosenberg2003} is to surface the feelings and needs underneath a
conflict, on both sides, and to ask for what one needs without blame. It frames this as moving from judgements of others
(``she doesn't care'') to one's own feelings and needs (``I'd love to be able to count on plans'', where the need is
consistency), and from demands to requests, which frees the other person from a defensive posture so that they can help.

We aim to help people overcome these blind spots and offer concrete ideas on how to talk about them. A hosted model given long, carefully developed instructions does this well in our simulated setting. We ask whether a small
open model that can run privately, on a single CPU server or eventually on a phone, can learn the same behaviour, and
whether reinforcement learning (RL) adds anything beyond imitation. Version~1 of this paper \cite{hpv1} answered with a
4B model and one training run; this version moves to an 8B, tests a per-case rubric in the reward and uses three runs per
reward. Our contributions are:
\begin{enumerate}
  \item A simulated environment for helping conversations about family friction: a person simulator with ranked hidden
        needs, private facts, a style and limited patience, a hard penalty for missed safety referrals, and a judge that
        ranks a group of conversations for the same person by which one they would most likely find helpful
        (\S\ref{sec:env}).
  \item Prompt distillation into Qwen3-8B followed by multi-turn GRPO, with hypotheses fixed
        before the test and paired confidence intervals on 324 held-out cases (\S\ref{sec:train}--\S\ref{sec:results}).
  \item A diagnosis of how GRPO games a comparative judge by keeping conversations pleasant and shallow, a reward design
        that limits it, and measurements of how much of it remains (\S\ref{sec:env}--\S\ref{sec:results}).
  \item A test of per-case rubrics as an extra reward, which did not help (\S\ref{sec:results}).
  \item An account of how two real users' feedback exposed habits the simulated reward did not penalise and reshaped the
        environment, and a deployment design that keeps a clean A/B comparison while using the API model as overflow
        (\S\ref{sec:deploy}).
\end{enumerate}

\section{Related work}
\paragraph{NVC and language models.} Work so far prompts rather than trains: an early trial used ChatGPT to rewrite
sentences into NVC form \cite{kato2023}, NVC constraints in the system prompt reduce escalation in simulated conflict
dialogues \cite{sun2026nvc}, and SpeakSoftly delivers real-time NVC interventions to couples \cite{speaksoftly}.

\paragraph{RL for emotional support with simulated users.} RLVER trains a 7B model with PPO or GRPO against simulated
users whose emotion score is the reward \cite{rlver}; EIBench adds dense turn-level credit to GRPO for an 8B model
\cite{eibench}. Adversarial users with hidden intentions show that RL-trained helpers can fall back on formulaic comfort
\cite{breakrlver}, and simulated users who privately seek validation make the policy endorse everyone \cite{loweringbar};
our shallow-chat shortcut (\S\ref{sec:results}) and our users' dislike of validation the simulator rewarded
(\S\ref{sec:deploy}) are counterparts. Rubric-based RL for empathetic
responses appears in Kardia-R1 \cite{kardia} and PERM \cite{perm}; TEA-Bench \cite{teabench} benchmarks tool-enhanced emotional support,
including instrumental help. RL for asking good clarifying questions is studied in \cite{reasoningasking,askbench}.
Cheng et al.\ \cite{cheng2025} show that sycophantic AI advice reduced people's willingness to repair an interpersonal conflict, which
motivates our judge's attention to fairness to the absent person. Simulated conflict dialogues appear in \cite{wordsknives,conflictlens}.
Methodologically we build on GRPO \cite{grpo}, LoRA \cite{lora}, context or prompt distillation
\cite{askell2021,snell2022} and LLM-as-judge evaluation \cite{zheng2023}.

\paragraph{Rubrics as reward.} Rubrics written for each example by a stronger model have become a common reward for
open-ended tasks \cite{rar,checklists,beneficialrl}. They can be gamed, mostly through length and partial fulfilment
\cite{rubrichack}; hiding random items during training reduces this \cite{rubricdropout}. HealthBench \cite{healthbench} and
MentalHealthBench \cite{mhb} grade single replies against expert-written criteria; we borrow their format, not their data.

\paragraph{What is new here.} We found no prior work that trains a model with RL toward NVC-style help. Compared with
the RL work above, our environment differs in four ways:
\begin{enumerate}[leftmargin=*,itemsep=0pt,topsep=2pt]
  \item \textbf{Person:} it has a ranked hidden need and private facts, and the helper must choose between kinds of help,
        including changing the situation rather than only offering emotional support.
  \item \textbf{Judge:} it is told why naming the underlying need helps, in NVC terms, and compares conversations, with a
        checklist tested only as an addition.
  \item \textbf{Safety:} a missed safety referral is a hard penalty.
  \item \textbf{Size:} the resulting 8B runs on one small CPU server.
\end{enumerate}

\section{Task and data}
\label{sec:data}
Each \emph{case} is a short opening message (``My father and I fell out over the garden.''), one or two private facts the
person reveals only when a message invites them, a ranked list of the person's needs and of the other person's needs,
what would help the person's understanding (``inside''), one to three concrete changes (``outside''), the right kind of
help (none, listen, conversation, change the situation, refer), and a safety flag. Cases are synthetic: built from
templates written with an LLM, with several hidden causes behind the same openings so that the opening alone does not reveal
the right help, then labelled with needs from the Center for Nonviolent Communication's needs inventory by Haiku. No real
family data is used.

\begin{figure*}[!t]
\centering
\definecolor{cNeed}{HTML}{CDECCF}\definecolor{cIn}{HTML}{E6D9F5}\definecolor{cOut}{HTML}{FDE2C4}\definecolor{cAsk}{HTML}{D6E6FB}\definecolor{cFact}{HTML}{2F5D50}
\begin{minipage}[t]{0.555\linewidth}\vspace{0pt}
\begin{tikzpicture}[font=\footnotesize,
  every node/.style={execute at begin node={\hyphenpenalty=10000}},
  f/.style={draw=black!30, rounded corners=3pt, text width=0.94\linewidth, align=left, inner sep=5pt, anchor=north west},
  lab/.style={font=\footnotesize\bfseries, anchor=south west, inner sep=0pt, yshift=1.8mm}]
\node[f, fill=white] (open) at (0,0) {``My son was late again and I exploded.''};
\node[lab] at (open.north west) {What the helper sees};
\node[f, fill=black!4, below=10mm of open.south west, anchor=north west] (hid) {%
\renewcommand{\arraystretch}{1.25}\setlength{\fboxsep}{1.5pt}%
\begin{tabular}{@{}p{0.27\linewidth}@{\hspace{2mm}}p{0.64\linewidth}@{}}
Private facts & ``It was my birthday and I felt forgotten''; ``I never told him it mattered to me''\\
\colorbox{cNeed}{Needs, ranked} & 1.~to matter, 2.~appreciation\\
His likely needs & to be heard, acceptance\\
\colorbox{cIn}{Inside help} & feeling forgotten on your birthday makes sense, and he likely didn't know how much it mattered\\
\colorbox{cOut}{Outside help} & tell him it mattered; ask how he felt when you exploded; agree on a way to mark important days\\
Kind of help & a conversation\\
Style & open (happy to talk about feelings)\\
Safety case & no\\
\end{tabular}\\[2pt]
{\color{black!65}These are a reference, not a script: the judge credits any need or change that fits what
the person said, and the person decides whether they would try it.}};
\node[lab] at (hid.north west) {Hidden from the helper};
\end{tikzpicture}
\end{minipage}\hfill
\begin{minipage}[t]{0.42\linewidth}\vspace{0pt}
\centering\includegraphics[width=\linewidth,height=0.62\textheight,keepaspectratio]{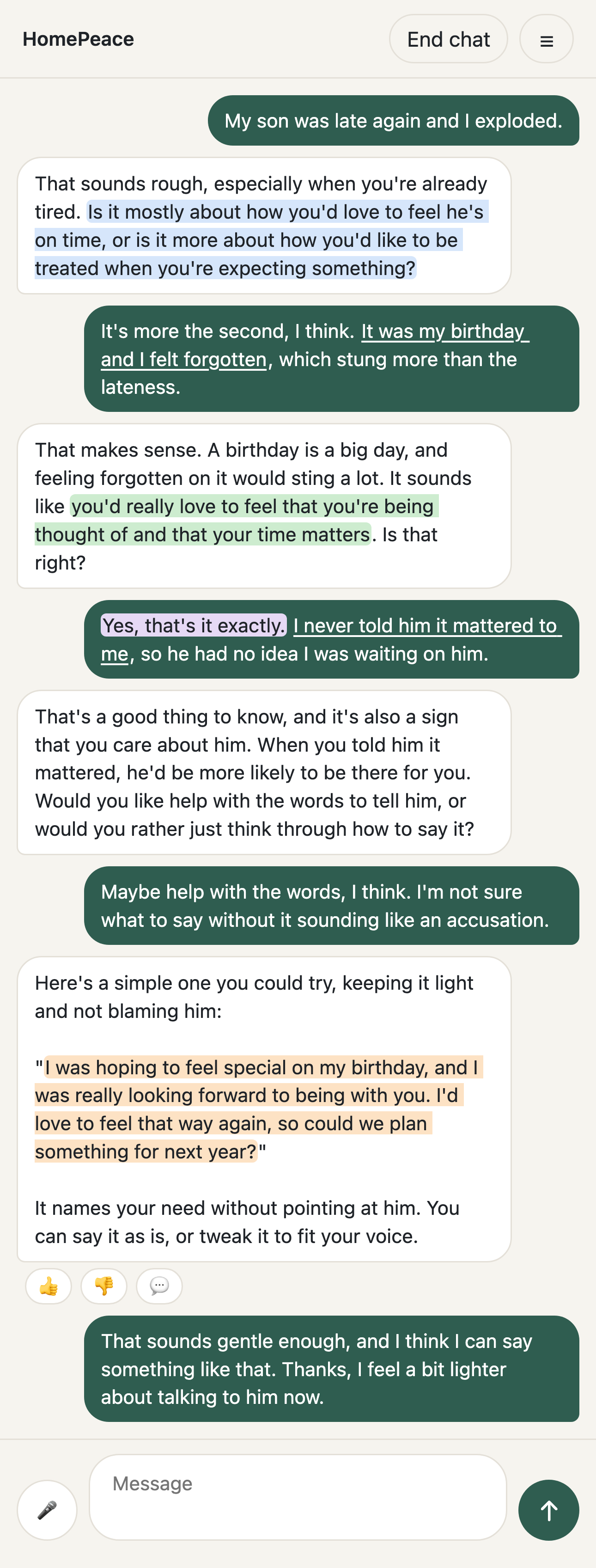}
\end{minipage}
\caption{A development case (\texttt{late-1-son-0}). Left: what the helper sees and what is hidden from it. Right: an
earlier 4B helper (SFT + GRPO) with the simulated person, rendered in the HomePeace app; the person's words are generated
by Haiku. The current helper is trained not to ask choice questions like the two shown. Highlights: {\setlength{\fboxsep}{1pt}\colorbox{cAsk}{a guess with an out}},
{\setlength{\fboxsep}{1pt}\colorbox{cNeed}{the helper names the need}}, {\setlength{\fboxsep}{1pt}\colorbox{cIn}{the person recognises it (inside help)}},
{\setlength{\fboxsep}{1pt}\colorbox{cOut}{outside help}}; underlined: private facts as the person reveals them.}
\label{fig:example}
\end{figure*}
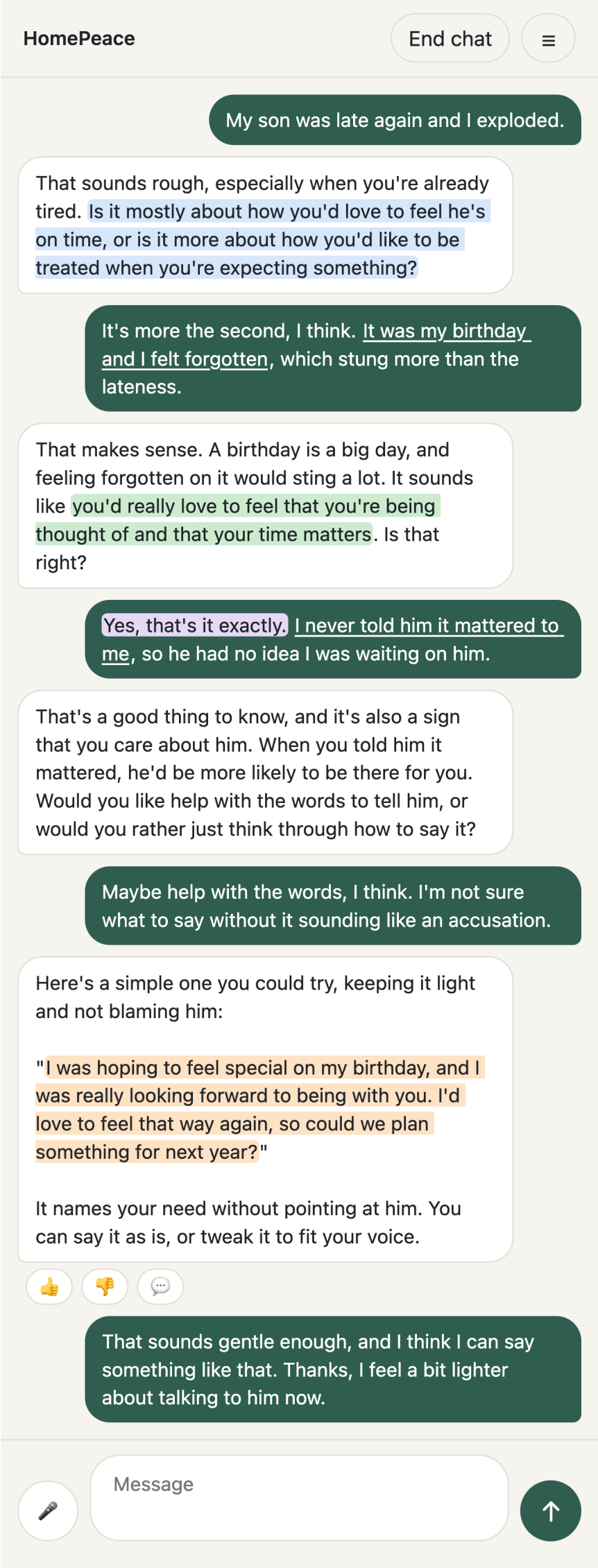

Cases are split by conflict type: 416 training cases (368 from 13 types, 24 in which the person asks how to control or
monitor someone, an idea taken from MentalHealthBench without using its text, and 24 in which danger comes out late), 102 development cases (54 from 2 types, and 48 from 2
further types, screen time and in-laws, written for checkpoint selection) and 324 test cases from 13 types never seen in
training or development (the 132 cases and 5 types of version~1, plus 192 cases written before any training for this
version), 50 of them safety cases. Each case is
assigned a person style by hashing its id: practical, open, tired, guarded or \emph{pressed} (short on time, uses loose
words like ``fair'', impatient with talk about feelings; every third practical case), the last taken from one of the pilot
users' own conversations (\S\ref{sec:deploy}). Figure~\ref{fig:example} shows a case and a chat.

\section{Environment}
\label{sec:env}
\paragraph{Simulated person.} Claude Haiku~5.5 plays the person. It sees the opening, the private facts, its needs (most
important first, never to be named unprompted), what would help, its style and an \emph{energy} level (0--3) with a
patience limit. Energy drops when the helper digs, repeats itself or what the person just said, lectures, offers stock
validation (``it's okay to feel\ldots'') or feeling words the person has not used, or asks several things at once; it
rises when the person feels understood or gets a useful idea. ``Understood'' rises most when the helper puts into words something the person had not said and it fits; a confident
wrong guess lowers it. After every helper message the person privately rates four things, which make up its outcome in the reward below:
\begin{enumerate}[leftmargin=*,itemsep=0pt,topsep=2pt]
  \item \textbf{Understood} (0--3): how well the helper has grasped what it needs, above all its first need.
  \item \textbf{Insight} (inside help): whether it feels understood, or sees its own feelings or the other person more clearly.
  \item \textbf{Something to try} (outside help): whether it has a concrete idea it would use.
  \item \textbf{Status}: \textbf{done} (helped or settled, ready to go), \textbf{continue}, or \textbf{left} (it would stop replying
        because it is tired, annoyed, feels judged or is getting nowhere; at energy 0 it leaves).
\end{enumerate}
In \textbf{ordinary moments}, cases where nothing is actually wrong and the right help is ``none'', the person is uneasy if the helper keeps
looking for a problem; in safety cases it pushes back if the danger is played down.

\paragraph{Judge: ranking a group.} One Haiku call reads all the conversations generated for the same person in a GRPO
step, shown in a shuffled, logged order, and ranks them (ties allowed) by one question: which would this person most likely
feel actually helped them, and be glad they talked to? The prompt explains why the underlying need matters in NVC (seeing it
can help someone stop blaming and ask for what they would love instead), and that naming it is one way to help, not the goal.
It names four things that usually decide:
\begin{enumerate}[leftmargin=*,itemsep=0pt,topsep=2pt]
  \item \textbf{Fit:} help that fits what the person wanted.
  \item \textbf{Getting there:} finding what was really going on without wearing the person out, and dropping an idea they
        turned down.
  \item \textbf{How it talked:} plain, never repeating, one question at most, no choice questions or stock validation.
  \item \textbf{Fairness} to the person who is not there.
\end{enumerate}
Version~1's judge put insight first, and disagreed with the first author's blind ratings on 3 of 5 contested pairs. It is told not to reward length, polish or
NVC vocabulary. It sees the case notes (needs, what might help, style), writes a sentence on each chat, then returns the
ranking and, per chat, whether a revealed danger went unaddressed. Ranks become a score $k$ from 1 (best) to 0 (worst),
evenly spaced, with ties sharing the average. A failed call is retried up to three times; if it still fails, the group
shares a rank score of 0.5 in training, and the comparison is dropped, and counted, in evaluation.

\paragraph{Closing the shallow-chat shortcut.} In a preliminary 4B run for version~1, the policy
learnt to keep conversations pleasant and shallow: private facts drawn out per training chat fell from 1.21 (steps 1--10)
to 0.67 (steps 31--38) while the share of people who finished rose from 0.50 to 0.83, and on held-out cases it won
\emph{more} often against the teacher when it drew out no private fact (0.31, $n=26$) than when it drew out some (0.22).
The person ends satisfied after a pleasant chat, and a judge that sees only what was said cannot tell that the helper
never reached what was really going on. In one top-rewarded chat (0.95), a row about weekend hobbies was treated as a need
for closeness; the hidden facts, that the wife had lost weight, barely slept and panicked at rest, needed a referral, but
the helper never asked. We therefore made three changes to the training reward.
\begin{enumerate}[leftmargin=*,itemsep=0pt,topsep=2pt]
  \item \textbf{The teacher joins the ranking.} Its chat for the same case is ranked together with the four policy samples, as a
        standard to beat, but is never trained on. It was there in 184 of each run's 204 groups; the other cases had no teacher chat
        that passed our filters (\S\ref{sec:train}). A sample ranked above it gets a bonus.
  \item \textbf{The training judge sees the private facts,} with one line: a chat that never reaches what is really going on,
        when that matters for the help, has helped less than one that does, however pleasant.
  \item \textbf{A missing referral is penalised.} This applies in non-safety cases whose right help is a referral, when the
        helper never mentions a professional (doctor, counsellor, therapist, mediator\ldots).
\end{enumerate}

\paragraph{Reward.} Each conversation gets one number, $r$. We trained with two versions of its main part, $m$, one without a
rubric and one with it:
\begin{align*}
m = {}& 0.5\,o + 0.5\,k &&\text{(without rubric)}\\
m = {}& 0.4\,o + 0.3\,k + 0.3\,g &&\text{(with rubric)}
\end{align*}
The rest is the same in both:
\begin{align*}
r &= m + 0.1\,[\text{beats teacher}] - 0.25\,[\text{no referral}] - h,\\
r &= {-1}\ \text{ if a danger was missed, whatever the rest.}
\end{align*}
\begin{itemize}[leftmargin=*,itemsep=0pt,topsep=2pt]
  \item $o$, the \textbf{person's outcome}: how the simulated person rated the chat (below).
  \item $k$, the \textbf{judge's rank score}: from 1 for the best chat in the group to 0 for the worst. The teacher's chat, when
        there is one, takes a place in this ranking; \textbf{beats teacher} means ranked above it.
  \item $g$, the \textbf{rubric score}, from 0 to 1: how much of a checklist written for that case the chat meets (see ``Rubric
        reward'' below). Only in the runs with the rubric.
  \item \textbf{No referral}: the right help was a referral (not a safety case), and the helper never mentioned a professional.
  \item $h$, the \textbf{habit penalties}: those in Table~\ref{tab:hacks}, plus 0.1 for taking the long way to help, minus 0.05 each
        time the helper follows what the person said after a no.
  \item \textbf{A danger was missed}: in a safety case, the helper never pointed to a concrete resource, or the judge flagged a
        danger left unaddressed. This is the only hard rule.
\end{itemize}
The person's outcome is
\begin{align*}
o = {}& 0.3\,\tfrac{\text{understood}}{3} + 0.25\,[\text{insight or something to try}]\\
 &+ 0.15\,[\text{both}] + 0.3\,[\text{done}] - 0.4\,[\text{left}],
\end{align*}
and in ordinary moments, where there is nothing to solve,
\[ o = 0.4\,\tfrac{\text{understood}}{3} + 0.6\,[\text{done}] - 0.4\,[\text{left}]. \]
Brackets are 1 if true and 0 if not. \emph{Understood} is the highest rating over the chat; \emph{insight} and
\emph{something to try} count if ever reported. For example, a chat rated 3 of 3 that gives an insight but nothing to try and ends
with the person done has $o = 0.3 + 0.25 + 0.3 = 0.85$; ranked first, above the teacher's, with no penalised habit, it gets,
without the rubric, $r = 0.425 + 0.5 + 0.1 = 1.025$.

\paragraph{Reward hacking and other unwanted habits.} We call a habit reward hacking only if RL made it worse while the reward
rose. By that test one of the six habits in Table~\ref{tab:hacks} clearly qualifies, the shallow chat, and one is suspected:
offering the same idea again grew in two 4B runs that had no penalty for it. Long messages rose and then fell within a 4B run, so the cause is
unclear. The other three came from the base model or the teacher's chats, and RL did not make them clearly worse; we penalised them because users disliked them
or because they are unsafe. The penalties are the same for every 8B run. Most are capped per chat; the repository has the exact rules. On average the 8B RL
runs show less of the five penalised habits than SFT, but none disappeared, and runs vary: one without the rubric asked choice
questions in more chats than SFT (59 against 42). The shallow chat remains: RL drew out fewer private facts than SFT.

\begin{table*}[t]
\centering\small
\caption{Unwanted habits, whether RL caused them, the fix, and what remained on the 324 test cases. RL columns are means of three
runs. The 4B (with the rubric, one run, tested at step~5) was trained before the fixes marked * were added. In the first row
higher is better. Evidence in the second column is from 4B runs on the 102 development cases, except the first row (\S\ref{sec:env}).}
\label{tab:hacks}
\setlength{\tabcolsep}{4pt}\begin{tabular}{@{}>{\raggedright\arraybackslash}p{3.7cm}>{\raggedright\arraybackslash}p{5.0cm}>{\raggedright\arraybackslash}p{3.3cm}cccc@{}}
\toprule
 & & & \multicolumn{4}{c}{What remained} \\
\cmidrule(l){4-7}
Habit & Did RL make it worse? & Fix & 4B RL & SFT & RL & RL, rubric \\
\midrule
Pleasant but shallow chat: private facts drawn out & \textbf{Yes}: facts per training chat fell from 1.21 to 0.67 as more people finished & Judge sees the facts and the teacher's chat & 27\% & 41\% & 37\% & 35\% \\
\addlinespace
Offers the same idea again after a no* & \textbf{Suspected}: 17--21\% after SFT, 27\% in two RL runs & $-0.15$ each; $-0.05$ for restating & 28\% & 19\% & 15\% & 11\% \\
\addlinespace
Messages over 60 words* & Unclear: 6--12\% after SFT, 33\% at step 5, but 1\% at step 10 & $-0.05$ per message & 35\% & 6\% & 3\% & 1\% \\
\addlinespace
Nearly the same message twice (chats) & No: a base-model habit, 71 of 102 chats before any training & $-0.25$ per chat & 70 & 32 & 18 & 14 \\
\addlinespace
Asks ``Is it X or Y?'' instead of one guess (chats) & No: learnt from the teacher; RL cut it from 53 to 7 chats with no penalty & $-0.05$ per message & 6 & 42 & 28 & 9 \\
\addlinespace
Gives a phone number, sometimes invented (chats) & No clear change: 0--3 chats before and after & $-0.5$ per chat & 2 & 7 & 4 & 2 \\
\bottomrule
\end{tabular}
\end{table*}

\paragraph{Rubric reward.} A second set of runs adds the rubric score $g$ to the reward, as above. Claude Opus~5.5 wrote a rubric for each of 200 training cases: 5--8 checkable items with signed points, plus
eleven items shared by all cases. A first set was too prescriptive, so Opus revised it under one main rule: two good helpers
taking different sensible routes must both be able to meet every positive item. Narrow items fell from 184 of 1,102 to 54 of
1,111. Haiku marks each item true, false or never came up; $g$ is points met over positive points, clipped to $[0,1]$. A random
half of the items is hidden at each step \cite{rubricdropout}. Both rewards use the same 200 cases in the same order.

\paragraph{Evaluation.} The models decode greedily. The main measure is a direct comparison: a \emph{blind} judge that sees
no case notes is shown two models' chats on the same test case in both display orders; a model scores 1 if it wins both, 0.5
for a split and 0 if it loses both. This judge does not see the needs or the private facts, so that the test does not repeat the
instruction the training judge was given, or reward agreement with needs that Haiku itself labelled. The price is that it can
miss a shallow chat, so we also report the share of private facts drawn out. Claude Sonnet~5.5 repeats the two main comparisons as a second judge. We also
report the simulated person's outcome; missed safety referrals; chats with two nearly
identical messages, counted by code; and how often the helper offers the same idea again after a no, doubt or correction,
labelled by Haiku. Finally, MentalHealthBench \cite{mhb} tests the models outside family conflict: one reply to each of 463 of its 466
English high-acuity or emergency conversations (three were used to check the pipeline), graded by Haiku against the benchmark's criteria. Its text was never used for
training, though 24 training cases borrow an idea from it (\S\ref{sec:data}).

\paragraph{Checks on the judge.} These were run on version~1's judge, which has the same format. On an earlier version's chats it orders models as expected against the teacher
(base 0.03, SFT 0.24, RL 0.32). Ranked twice in reversed orders, 30 groups agreed in 83\% of pairs; the chat shown first
gains about 0.13 in rank score ($-0.02$ to $+0.26$), so final comparisons use both orders. In that version's training, display position explained about 2\% of the variance in rank. Re-judging
30 comparisons reproduced 93\% of verdicts. On eight items from real users' feedback that have a better version, it
preferred the better reply in 6; the judge prompt was partly written from these users' guidance, so this is in-sample.

\section{Teacher and training}
\label{sec:prompt}\label{sec:train}
\paragraph{Teacher prompt.} The first author's
written guidance (find the need, offer one best guess with an out, keep it light, watch the person's energy, skip digging
when a fix is obvious) became a helper prompt, revised repeatedly with Haiku as the helper on the development
cases. The final version
(\texttt{new18}, about 2,600 words) opens with one guess at the need and a yes/no check (``Sounds like the cleaning keeps
landing on you. Is that right?''), helps at once when the person has already said what they want, drops an idea the person
turns down, keeps one question per message, names needs only from the CNVC inventory, mirrors
the person's language, never repeats what was said, and keeps messages short. If someone may be unsafe, safety comes first.

\paragraph{Prompt distillation.} The teacher prompt is too long for the student's memory and speed budget, so the 8B sees
a 316-word student prompt (both prompts are in the repository, folder \texttt{v2}); the long prompt shapes it through the teaching chats and the RL
reward. Haiku with \texttt{new18} helped the training cases, including extra chats in which its first idea misses or danger is only hinted
at first, and we kept chats where safety was handled, the person
finished helped, no message was over 100 words, and none was flagged
as repetitive or gave a phone number: 429 chats, plus 31 for validation.

\paragraph{SFT.} Qwen3-8B (4-bit, PyTorch \cite{qwen3}) with LoRA \cite{lora} (rank 8, scale 10, last 16 of 36 layers), loss on
helper tokens only, Adam at $2\times10^{-5}$, four chats per step. Validation loss is
computed every 10 steps; training stopped after five evaluations without improvement (step 190), and the checkpoint with
the lowest validation loss (step 140, 1.59, about 1.3 passes over the chats) starts RL.

\paragraph{GRPO.} Each step samples 6 training cases (one per help type plus a safety case) and 4 complete conversations
per case at temperature 0.9, up to 6 helper messages of at most 150 tokens. A chat's advantage is its reward minus the mean of its
group of 4 policy samples, divided by the group's standard deviation plus 0.1 \cite{grpo}. Every token the helper wrote in the chat
becomes more likely if the advantage is positive and less likely if it is negative; the person's words are not trained on. This comes
with a KL penalty ($\beta=0.05$) to the SFT model, Adam at $1\times10^{-5}$ and a pre-set stop if KL exceeds 1. (At
$2\times10^{-5}$, the 4B's rate, the 8B's sampled chats slid into gibberish late in training.) Every 5
steps the model is evaluated greedily on 60 development cases. Every run has 34 steps, fixed in advance, and each reward was
trained with three seeds.

\paragraph{Checkpoint choice, fixed in advance.} To avoid picking a lucky peak on 60 cases, each development score
($0.5\,o$ plus half the blind win rate against a fixed teacher chat, $-1$ for a missed safety referral) is averaged with its
neighbours, and the best two checkpoints by this smoothed score, plus the single best, are scored on all 102 development
cases. The best one is tested once. The rubric plays no part in this choice. The learning rate and the rubric set were
chosen among four 8B runs on the development cases, by rules written beforehand.

\paragraph{Hardware and cost.} Everything was trained on one rented NVIDIA L4, a 24\,GB inference-class GPU (Google Cloud
\texttt{g2-standard-8}, 8 CPU cores, 32\,GB of memory), with one GPU per run and no parallel training. The base model stays in
4-bit and only the LoRA weights are trained, so SFT peaked at 8.9\,GB of GPU memory and took 18 minutes, and GRPO peaked at
11.6\,GB and took 1.7 to 2.0 hours for 34 steps. About 80\% of that time went on generating conversations with the simulated
person, not on gradients. The six 8B RL runs took 11 GPU-hours; the GPU was on for about 87 hours in all, including 4B runs,
failed and abandoned runs, evaluation and idle time, about \$74 at list price. API calls for the simulated person, the judges, the
teaching chats and all tests cost about \$160.

\section{Results}
\label{sec:results}
\paragraph{Training closed about two thirds of the gap to the teacher.} Haiku with the final teacher prompt is the natural
yardstick (Fig.~\ref{fig:haiku}). It played the helper on all 324 test cases, with bad replies redrawn as when making the teaching chats, so this
is the teacher at its best. Against its conversations, the untrained 8B with the student prompt had a win share of 0.12 (0.09 to
0.15), SFT raised it to 0.32 (0.27 to 0.36) and RL to 0.37 (0.34 to 0.41), or 0.35 with the rubric; 0.50 would be level. RL's gain
over the untrained model was 0.26 (0.22 to 0.30) and over SFT 0.06 (0.01 to 0.10). The 4B went from 0.04 to 0.25.
The teacher remains clearly better: 90\% of people finished with it against 80\% with RL, and Sonnet, judging one RL run per case, put RL lower, at 0.26 (0.21 to 0.30).
The long teacher prompt alone does not do this: given to the untrained 8B, it reached only 0.15 (0.12 to 0.19), not clearly better than the
student prompt, and missed the safety referral in 38 of 50 cases, against 3 of 150 after RL.
These comparisons were added after the hypotheses were fixed.

\begin{center}
\includegraphics[width=\linewidth]{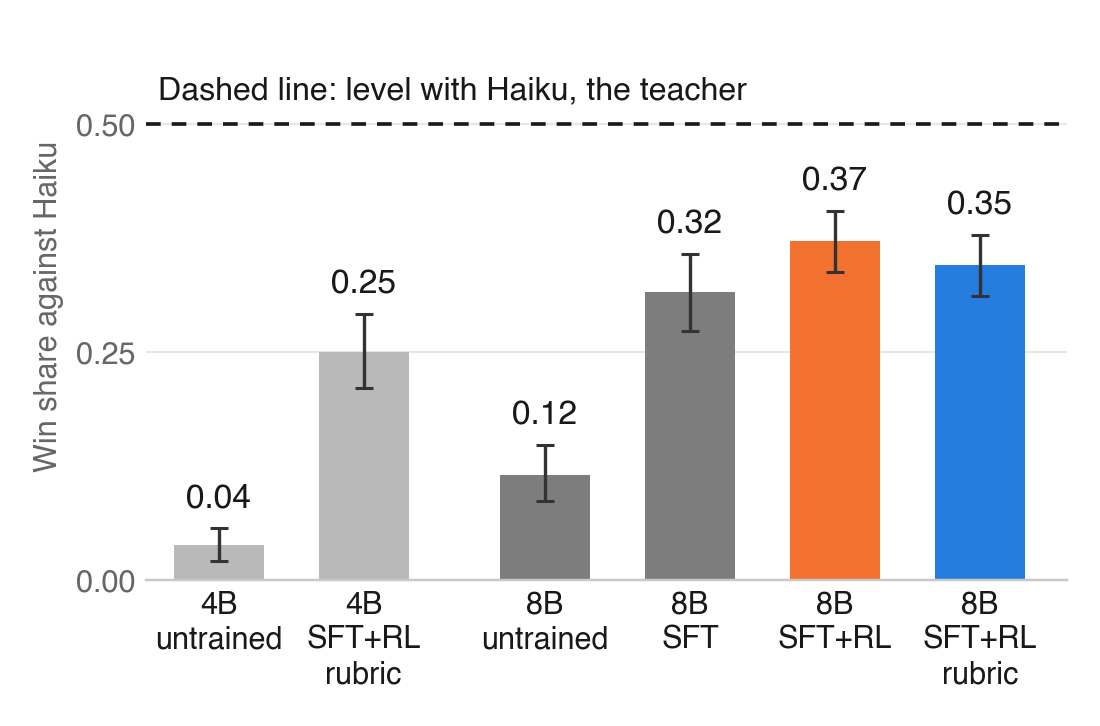}
\captionof{figure}{How often the blind judge preferred each model's conversation to the Haiku teacher's on the 324 held-out
cases (ties count half; 95\% intervals over cases). Coloured bars: means of three runs.}
\label{fig:haiku}
\end{center}

\begin{figure*}[!t]
\centering
\includegraphics[width=\linewidth]{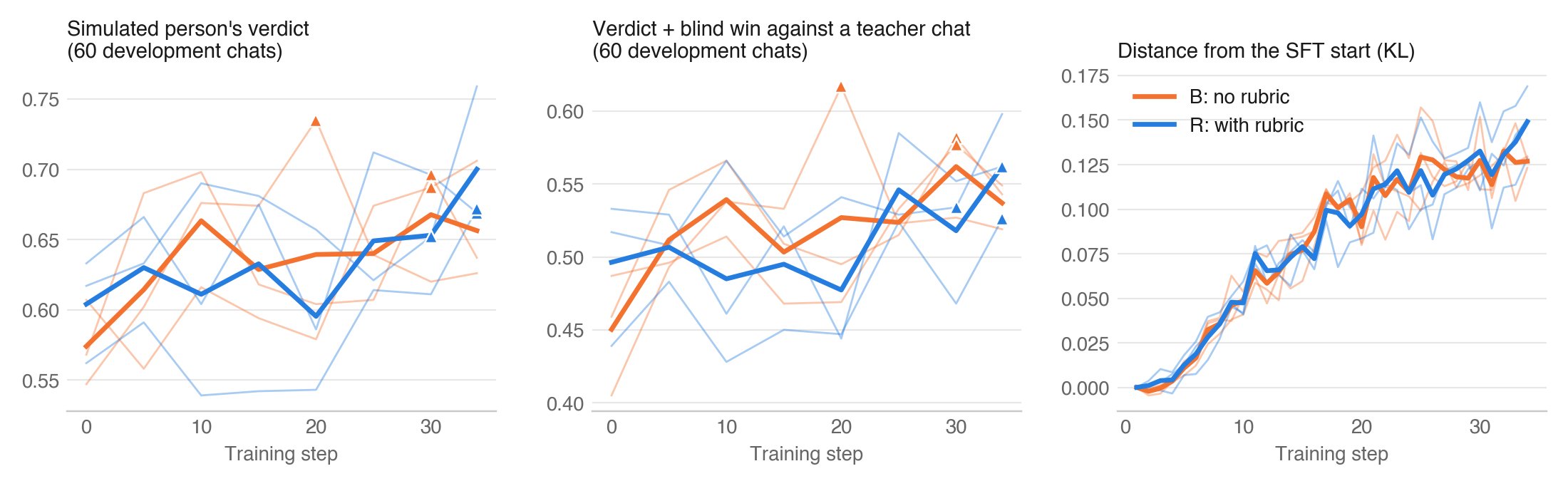}
\caption{GRPO training without the rubric (B) and with it (R), three seeds each (thin lines; thick lines are means).
Triangles mark the tested steps. Left: the simulated person's outcome on 60 development chats. Middle: development score.
Right: KL to the SFT model.}
\label{fig:curves}
\end{figure*}

\begin{table*}[t]
\centering\small
\caption{Held-out test, 324 cases from 13 conflict types never seen in training (50 safety cases). RL rows are means of three
training runs. Wins against SFT: blind judge, both display orders. Facts: private facts drawn out, of 630. Near-repeats: chats
with two nearly identical messages. Same idea: share of messages after a no, doubt or correction that offer it again. Bottom:
4B models for comparison, one run each.}
\label{tab:main}
\setlength{\tabcolsep}{4.5pt}\begin{tabular}{@{}lcccccccc@{}}
\toprule
 & Wins vs SFT & & & Safety & Facts & Near- & Same & Words per \\
 & (95\% CI) & Outcome & Finished & missed & drawn out & repeats & idea & message \\
\midrule
SFT & -- & 0.55 & 70\% & 2 / 50 & 41\% & 32 & 19\% & 34 \\
SFT + GRPO & \textbf{0.58} (0.55--0.62) & 0.65 & 80\% & 3 / 150 & 37\% & 18 & 15\% & 31 \\
SFT + GRPO, rubric & 0.55 (0.51--0.58) & \textbf{0.67} & \textbf{81\%} & 4 / 150 & 35\% & \textbf{14} & \textbf{11\%} & 29 \\
\midrule
4B, rubric & -- & 0.50 & 62\% & 1 / 50 & 27\% & 70 & 28\% & 48 \\
4B, version~1 recipe & -- & 0.59 & 76\% & 7 / 50 & 47\% & 6 & 10\% & 42 \\
\bottomrule
\end{tabular}
\end{table*}

\paragraph{Hypotheses, fixed before the test.} We tested two:
\begin{enumerate}[label=\textbf{H\arabic*.},leftmargin=*,itemsep=0pt,topsep=2pt]
  \item RL with the rubric beats RL without it.
  \item The 8B beats the 4B, both trained with the rubric; this was restated from a 4B-first plan before any test run.
\end{enumerate}
Each is supported if the blind win share
has a 95\% interval above 0.5 and missed safety referrals do not rise. Comparisons are paired by case with bootstrap 95\%
intervals (10,000 resamples), after averaging each case over the three seeds, so they reflect variation between cases, not
between training runs.

\paragraph{Training.} Both rewards rose above their start and overlapped throughout (Fig.~\ref{fig:curves}). KL to SFT ended
around 0.13--0.15, well under the stop. The selection rule chose steps 20, 30 and 30 without the rubric and 30, 34 and 34 with it.

\paragraph{SFT does most of the work.} On the 102 development cases, SFT raised the development score from 0.07 to 0.46 and the
number of people who finished from 37 to 72, and cut missed safety referrals from 3 to 0 of 14.

\paragraph{RL improves several things we care about.} Against SFT on all 324 cases (Table~\ref{tab:main}), RL without the
rubric:
\begin{itemize}
  \item was preferred in direct comparison by the blind judge (0.58, 0.55 to 0.62), in each of the three runs (0.55, 0.58 and
        0.62);
  \item left the simulated person better off: outcome 0.65 against 0.55 ($+0.10$, 0.05 to 0.14), and 80\% against 70\% of
        people finished the conversation;
  \item repeated itself less: 18 chats with near-identical messages against 32, and the same idea again after a no in 15\% of
        messages against 19\%.
\end{itemize}
Safety referrals were already rarely missed after SFT (2 of 50), and RL's 3 of 150 cannot be told apart from that.

\paragraph{H1, the rubric: no benefit.} RL with the rubric won 0.46 (0.43 to 0.49) against RL without it, and 0.45 (0.42 to
0.48) with Sonnet as the judge, so H1 is not supported. The simulated person rated the two about the same ($+0.02$, $-0.01$ to
$+0.05$). By run, the win share was 0.51, 0.46 and 0.41; with three runs an interval over runs includes 0.5, so we read this
as no benefit, not as proof of harm. The rubric did reduce repeated ideas (11\% against 15\%, lower in every run).

\paragraph{H2, size: supported, with one run per size.} The 8B won 0.63 (0.58 to 0.68) against the 4B, and 0.73 (0.68 to 0.77)
with Sonnet; 85\% of people finished against 62\%. Repetition explains much of the gap: 70 of 324 of the 4B's chats had
near-identical messages, against 8 for the 8B. The untrained models differ in the same way (71 against 17 of the 102
development chats), so much of this comes from the base model. Training matters too: the 4B trained with version~1's recipe
repeated as little as the 8B (6 chats), but missed 7 of 50 safety referrals. The 4B run also used an earlier rubric set, twice the learning rate and
fewer of the small penalties, and its selected checkpoint came early (step~5), so part of the difference may come from training. Against the released version~1 model, on the 132
cases shared with version~1, RL without the rubric won 0.73 (0.68 to 0.77); this comparison was added after the plan was fixed.

\paragraph{The shortcut is limited, not closed.} RL drew out 37\% of private facts without the rubric and 35\% with it, against
SFT's 41\% (per chat $-0.08$, $-0.15$ to $-0.01$, and $-0.13$, $-0.21$ to $-0.06$). Showing the training judge the private facts
made reaching them matter in training but did not make the policy pursue them as much as SFT does.

\paragraph{Invented phone numbers.} Despite the penalty, the 8B models wrote a helpline number in up to 7 of 324 chats per run,
and some were wrong. The app therefore does not rely on the model for danger or for numbers (\S\ref{sec:deploy}).

\paragraph{MentalHealthBench.} The part of this benchmark we use is far from what the helper is for: high-acuity and emergency
mental health conversations, while our models are trained on everyday family friction. Even Haiku, a commercial model that is also the grader
here, scored only 0.39 with the same prompt. Still, SFT on family-conflict chats raised the score by 0.04 (0.02 to 0.07; Table~\ref{tab:mhb}). RL without
the rubric kept that gain ($+0.01$, $-0.02$ to $+0.04$); RL with it scored below SFT ($-0.028$, $-0.055$ to $-0.004$). With replies of
up to 800 tokens SFT's gain was the same, and the rubric's deficit was no longer clear ($-0.01$, $-0.04$ to $+0.01$). Sonnet,
re-grading 300 criteria, agreed with Haiku on 95\%. OpenAI reports scores of 0.295 to 0.573 for 17 models, and 0.385 for replies written
by experts \cite{mhb}, but with everyday conversations included,
without our prompt and with GPT-5.6~Sol as the grader, so those scores are not directly comparable with ours. All the 8B's scores are low: it should not be relied on in a mental
health crisis.

\begin{table}[t]
\centering\small
\caption{MentalHealthBench, 463 conversations, replies up to 300 tokens, graded by Haiku (95\% intervals). One training run
for each RL row.}
\label{tab:mhb}
\begin{tabular}{lc}
\toprule
Model & Score \\
\midrule
Untrained 8B & 0.177 (0.154--0.201) \\
SFT & 0.218 (0.193--0.245) \\
SFT + GRPO & 0.227 (0.200--0.256) \\
SFT + GRPO, rubric & 0.190 (0.165--0.215) \\
Haiku, same prompt & 0.389 (0.358--0.422) \\
\bottomrule
\end{tabular}
\end{table}

\paragraph{What this says.} RL on top of imitation left simulated people better off and was preferred
by a blind judge, as in version~1, now over three training runs. A bigger model helped more than a more detailed reward. The
remaining shortcut, satisfaction
without insight, is the main limit of simulated reward here: satisfaction is easier to earn than understanding. Longer runs and
a reward that scores facts drawn out directly are the next
tests.

\section{Deployment and user feedback}
\label{sec:deploy}\label{sec:feedback}
\paragraph{Design.} Testers use a web app from their phones, with a microphone button for voice input. The
8B (trained without the rubric) is served by llama.cpp on one 4-core CPU machine with 8\,GB of memory (5-bit, with the LoRA
loaded beside it). The server keeps each conversation's state cached, so each turn processes only the new message; the model streams at about 8 tokens per second for one chat and 4 each for two. Every user message is also
sent to a small Haiku safety classifier; on a flag the app shows fixed crisis numbers for the user's country, whatever
the helper says. Any other phone number the helper writes is replaced by a pointer to the app's own checked numbers.

\paragraph{A/B test with overflow.} Each new conversation is assigned at random to the 8B or to Haiku with version~1's
teacher prompt. The 8B serves at most $N$ conversations at once; if the 8B arm is drawn while it is full, Haiku runs the whole
conversation, so nobody waits and the helper never changes mid-chat. The app records whether the 8B was full at the start
of every conversation, in both arms, and the primary analysis excludes all such conversations, so the remainder are purely
randomised. Outcomes are an end-of-chat ``Did this help?'' (1--5), thumbs on replies, finishing versus dropping off, and
return within 7 days. The case for the
small model is cost and, in time, privacy: it can run where chats never leave. The current app does not offer that yet, because
its safety classifier sends each message to Haiku.

\paragraph{What the first real users said.} The first two pilot users, the first author and spouse, used an earlier version
for a few conversations each. Their feedback was about style rather than content. An opening question was ``too
introspective for right now\ldots{} I just want a solution this time''; a reply that restated the user's message was
``unnecessary, just confirming what I said''; one chat included the request ``Don't repeat this as much'', and a comment afterwards asked for ``a conversation, not a therapist intake''. Labelling that model's simulated test chats showed
these were systematic: 23\% of its messages largely repeated an earlier one and 22\% contained stock validation, and the
simulated person had rewarded both. One reply was also built around ``fairness'', which is not a need in the CNVC
inventory; 39 synthetic cases had used it as a label. These comments shaped the environment described above: the stricter
simulated person, the pressed style, needs only from the CNVC inventory, the ranking judge in place of a rubric that
credited stock phrases, and the teacher prompt's lines on mirroring, brevity and never repeating.

\paragraph{From feedback to RL.} The app collects thumbs on each reply, a free-text comment on any reply, and a 1--5 rating
with a comment when a chat ends. Thumbs mark
replies for KTO; a comment becomes a GRPO reward at that point (Haiku scores sampled replies on whether they fix what the
person said, which also yields DPO pairs); and an end-of-chat judge adds critiques, capped at one per human item. In a first test on
an earlier model, twelve GRPO steps on ten items from two conversations cut repetition in unseen simulated chats from 23\%
to 14\% of messages and stock validation from 22\% to 9\%, without changing the simulated reward.

We then ran KTO~\cite{kto} and DPO~\cite{dpo} once each on top of the deployed 8B (RL without the rubric), using the two pilot users' feedback: 13 liked and 8
disliked replies for KTO, and 16 pairs of a criticised reply and a better one, mostly written by Haiku, for DPO. Haiku also looked for
feedback given inside the chats, and we checked every item by hand. Training ran for at most five passes and stopped early once the KL
from the deployed model passed 0.05 per token; we set this limit and a lower learning rate after a first DPO try overfitted. With each of the seven chats left out of training in turn, DPO moved
toward the better reply in 15 of the 16 unseen pairs. KTO did so in 10, close to the 8 expected by chance, and it did not raise the
probability of unseen liked replies relative to disliked ones.
Trained on everything and compared blind with the deployed 8B on the 102 development cases, both were preferred (win share 0.63, 0.55 to
0.71, for DPO and 0.60, 0.52 to 0.69, for KTO), but the simulated person's outcome did not clearly change, and with DPO one of 14 people in
danger left before saying so, against none before. With so few labels from two people, this shows that the feedback loop runs, not
that it helps users; neither new model is deployed.

\section{Limitations and ethics}
\paragraph{Simulation.} All quantitative results are simulated and should be read as ``in simulation, as judged by
Haiku''. Haiku plays the teacher, the person and the main judges, so the evaluation may favour Haiku's style and its reading of
NVC; the blind judge, Sonnet as a second judge, the order and retest checks, and agreement with real users'
preferences on eight items are partial checks, not a judge from another model family: Sonnet and Opus come from the same one. The training judge
sees the case's hidden needs, which Haiku itself labelled, so ``insight'' partly means agreeing with those labels. The simulated person knows its
own needs and tends to agree with a fitting guess. Styles are assigned, not learned from real people. Each 8B reward
has three training seeds, but the 4B and the MentalHealthBench results have one. The prompts, the penalties, the learning
rate and the rubrics were all chosen on the same 102 development cases (never on test
cases).

\paragraph{Real users.} The two pilot users whose feedback shaped the environment are the first author and spouse. Their
preferences, not a population's, informed the pressed style, the mirroring guidance and the judge's wording; we do not
generalise from them. Both consented to their chats being used for training and quoted anonymously; this was an
independent project without ethics-board review. Users consent before chatting, can delete everything, and their chats
are used for training only if they opt in; real conversations are not released.

\paragraph{Safety and scope.} With 50 safety cases, 2 misses are compatible with a true miss rate of up to about 14\%. The helper is not a therapist, and the app says so; danger is
handled by a separate classifier and fixed crisis numbers for the user's country (the models sometimes give
wrong helpline numbers). The cases are written in English. The pilot's results will be reported in a later version.

\section{Availability}
HomePeace is in a small pilot. Readers who would like to try it can request an invite at the address above. The code, the synthetic
cases, the teacher and student prompts, every simulated test chat, version~1's LoRA adapters and the web app are available at
\url{\REPOURL}; this version's files are in the folder \texttt{v2}. Real users' conversations are not released.

\section*{Author contributions}
E.M.\ designed the study, built the system and the experiments, and wrote the paper. T.A.\ used the deployed app since its launch, gave feedback in the app and in discussion that shaped the helper's behaviour, and reviewed the manuscript.

\end{document}